\documentclass[conference,onecolumn,12pt]{IEEEtran}
\IEEEoverridecommandlockouts
\usepackage[letterpaper,margin=1in]{geometry}
\usepackage{cite}
\usepackage{amsmath,amssymb,amsfonts, amsthm}
\usepackage{graphicx, float}
\usepackage{textcomp}
\usepackage{xcolor}
\usepackage{graphics}
\usepackage{csquotes}
\usepackage{subcaption}
\usepackage{multicol}
\usepackage{lipsum}
\usepackage[bookmarks=false]{hyperref}
\usepackage{float}
\usepackage{tabularx}
\usepackage{authblk}
\usepackage{multirow}
\usepackage{tikz}
\usetikzlibrary{matrix}
\usepackage{xparse}
\usepackage{soul}
\usepackage{algorithm}
\usepackage{algorithmic} 
\usepackage{booktabs}
\usepackage{url}

\usepackage{wrapfig}
\def\BibTeX{{\rm B\kern-.05em{\sc i\kern-.025em b}\kern-.08em
    T\kern-.1667em\lower.7ex\hbox{E}\kern-.125emX}}

\ExplSyntaxOn
\NewDocumentCommand{\avercalc}{O{1}+m}{%
  \clist_set:Nn \l_tmpa_clist {#2}%
  \fp_zero:N \l_tmpa_fp
  \clist_map_inline:Nn  \l_tmpa_clist {
    \fp_add:Nn \l_tmpa_fp {##1}
  }
  \fp_eval:n { round(\l_tmpa_fp/\clist_count:N \l_tmpa_clist, #1)}
}
\ExplSyntaxOff

\newcommand*{\affaddr}[1]{#1} 
\newcommand*{\affmark}[1][*]{\textsuperscript{#1}}
\newcommand*{\email}[1]{\textit{#1}}

\theoremstyle{definition}

\begin{document}


\title{Severity Resolution through Adaptive Metric Acquisition \\}

\author[]{}

\author{Bipin Chhetri\affmark[1], Sandesh Poudel\affmark[2],
  Dipendra Karki\affmark[2], Manish Gopali\affmark[3],  Akbar Siami Namin\affmark[1]\\
\affaddr{Department of Computer Science\affmark[1]}, 
\affaddr{Texas Tech University\affmark[1]}\\ Tribhuvan University \affmark[3],
\affaddr{Wright State University\affmark[2]}\\
\email{\{bipin.chhetri, akbar.namin\IEEEauthorrefmark{2}\}}@ttu.edu, \email{manishggopali@gmail.com}\\
\email{\{poudel.24, karki.22\}}@wright.edu 
}

\maketitle

\begin{abstract}

Predicting CVSS metrics from a vulnerability description does not identify which additional facts are needed to establish its severity category. We present a severity-resolution framework that represents each vulnerability as a set of candidate CVSS v3.1 vectors, selects one metric question at a time, and reports a category when all remaining vectors agree. We evaluate eight supervised prediction-model families and fixed, greedy, and finite-horizon question-selection policies on 152,975 NVD-scored CVEs using chronological splits. When questions are answered using recorded NVD values, SecureBERT correctly resolves 88.1\% of test CVEs within four questions, with 3.4\% falsely resolved. DistilBERT achieves the highest two-question correct-resolution fraction of 50.9\%. Two-step planning improves correct resolution over greedy category-entropy selection by at most 3.8 percentage points across the reported comparisons and performs worse in several larger-budget settings. When recorded CNA values supply the answers under hard filtering, false-resolution fractions range from 13.5\% to 15.6\% across three evaluated models at four questions. These disagreements are measured against NVD assessments rather than independently adjudicated truth. The results show that metric-prediction accuracy alone does not establish resolution reliability and support evaluating candidate-set inclusion, answer availability, and false resolution alongside correct resolution.

\end{abstract}


\section{Introduction}

The Common Vulnerability Scoring System (CVSS)\cite{mell2006common} provides a standardized framework for evaluating  vulnerability severity using eight  base metrics. Several machine learning (ML)-based \cite{manai2024helping} and large language model (LLM)-based\cite{ozer2026evaluating} approaches have shown promising performance in predicting CVSS metrics from vulnerability descriptions. However, higher predictive accuracy does not necessarily ensure correct severity assessments, as errors in individual metrics can largely alter the resulting severity score. Conventional approaches rely on individual predictions to construct a complete severity vector without considering uncertainty in metric assignments. 
Existing approaches to vulnerability assessment adopt different scoring and prioritization strategies. The Exploit Prediction Scoring System (EPSS)\cite{jacobs2021exploit} estimates the likelihood of vulnerability exploitation using  observed exploitation data but doesnot resolve uncertainty in CVSS severity assessments.  CVSS-BERT\cite{shahid2021cvss} adopts BERT classifiers to predict the eight Base metrics and calculate the severity score, but does not consider alternative candidate vectors.  Machine learning-based conversion of CVSS v2.0 to v3.x \cite{nowak2023support} achieves 90\% accuracy for individual metrics but only 63\% accuracy for the complete severity score. Other approaches automate the CVSS  assessment\cite{balsam2025automatic} to reduce manual scoring, but do not directly investigate how multiple plausible CVSS vectors can be progressively reduced to determine a severity category under a limited question budget. 

To address this gap, we investigate severity resolution through sequential verification of uncertain CVSS metrics. Under CVSS v3.1, eight Base metrics produce 2,592 possible complete vectors with different metric combinations potentially resulting in the same severity category. Rather than verifying every metric value, our approach selects informative metric questions to eliminate incompatible vectors until the remaining candidates agree on a severity category. However, selecting which metric to verify next becomes challenging under a limited question budget. We ask whether lookahead improves correct resolution at a fixed maximum question budget, whether improved metric prediction translates into improved resolution, and how outcomes change when recorded CVE Numbering Authority (CNA) values replace the NVD reference answers. The contributions are:

\begin{enumerate}
    \item We formulate CVSS v3.1 severity resolution as sequential metric acquisition over candidate vectors and establish conditions for agreement with the reference category.
    

    \item We evaluate eight models on 152,975 National Vulnerability Database (NVD)-scored CVEs with chronological splits, comparing fixed, greedy, and finite-horizon acquisition policies on prediction quality, reference inclusion, set size, and resolution outcomes.
    
    \item We assess correct and false resolution using CNA answers and validation-derived compatibility sets, treating NVD agreement as the evaluation reference.
\end{enumerate}

The rest of the paper is organized into the following sections. The related work is discussed in Section \ref{sec:related}. The technical overview in section \ref{sec:overview} introduces the prediction models. Section \ref{sec:method} presents the severity resolution framework. Section \ref{sec:experiment} describes the dataset preprocessing, training setup and evaluation protocol. The results on prediction quality, correct and false resolution, and per-metric agreement are presented in Section \ref{sec:result}. Section \ref{sec:discussion} presents the discussion and limitations of this work. Section \ref{sec:conclusion} concludes the paper with future work. 

\section{Related work}
\label{sec:related}
CVSS-BERT\cite{shahid2021cvss} uses eight BERT classifiers with gradient based  saliency to identify influential words achieving accuracies ranging from 83.79\% to 96.07\%. However, it does not consider alternative vectors and mispredictions can alter severity. In the security domain, hierarchy-aware RoBERTa with parent-class embeddings addresses class imbalance in CWE classification\cite{chhetri2026mitigating}
CVEDrill \cite{aghaei2023automated} combines SecureBERT and TF-IDF features to predict CVSS metrics on 28,090 NVD CVEs achieving a weighted accuracy of 80\% -- 96\% and a micro F1 score of 80\% -- 95\%.  However, the study does not evaluate sequential verification.
BERT-Based Classification of CVSS Metrics\cite{anggita2025bert}  uses eight separate BERT-small classifiers with gradual encoder unfreezing and focal loss to address class imbalance. It achieves accuracy of 84.72\% and Mean Absolute Error (MAE) of 0.4301, but performs poorly on Low-category vulnerabilities with an F1 score of 0.5429.
WSymBERT\cite{mirtaheri2026wsymbert} integrates an SBERT encoder using expert lexicons and KeyBERT keyword metric specific classifier achieving mean accuracies of 96.2\% on 153,106 NVD records and 94.7\% on 101,735 combined records.  However, it uses random stratified splits and does not establish temporal generalization to future vulnerabilities.  
AutoCVSS \cite{sanvito2025autocvss} leverages predictions from several LLM models by evaluating several prompting strategies ( zero-shot and retrieval-based few shot) against supervised baselines. With the benchmark with abundant data (over 27K CVE records), the supervised CVEDrill achieves a metric accuracy of 92.9\%  and severity MAE of 0.549. However, the evaluation focuses on predictive performance  rather than resolving severity uncertainty through sequential questions under a limited review budget. 



CIVS \cite{mirtaheri2025civs} combines GPT-4 and fine-tuned GPT-3.5-Turbo predictions on 137,546 NVD records, reporting a 10\% MSE reduction and macro-F1 of 0.76. It does not evaluate severity resolution under a fixed question budget. XplainCVSS \cite{beddies2026xplaincvss} evaluates feature-attribution faithfulness and temporal drift across ten models on 173,202 CVEs. SecureBERT performs best, with macro-F1 of 77.4\% and severity-score MAE of 0.934.

\section{Technical Background}
\label{sec:overview}

 We evaluate eight models for predicting CVSS base metrics from vulnerability descriptions.
Term Frequency–Inverse Document Frequency (TF-IDF) \cite{sparck1972statistical} is a statistical feature extraction technique that weights terms based on their frequency within a document. TF-IDF with logistic regression uses weighted lexical features to predict each metric separately. Three neural models learn embeddings from scratch: fastText \cite{joulin2016fasttext} averages word and n-gram embeddings, TextCNN \cite{kim2014convolutional} extracts local patterns through convolution and max pooling, and BiLSTM \cite{graves2005framewise} combines bidirectional sequence encoding with attention pooling. Four pretrained encoders provide contextual representations: DistilBERT \cite{sanh2019distilbert}, a distilled BERT model; SecureBERT \cite{aghaei2022securebert}, a RoBERTa-based model trained on cybersecurity text; ModernBERT-base \cite{warner2025smarter}, which combines local and global attention; and DeBERTa-v3-large \cite{he2021debertav3}, which uses disentangled attention and replaced-token pretraining.

\section{Method}
\label{sec:method}
\subsection{CVSS v3.1 Scoring}

The CVSS v3.1 base metric group describes a vulnerability with eight categorical metrics \cite{cvss31}, namely attack vector (AV, four values), attack complexity (AC, two), privileges required (PR, three), user interaction (UI, two), scope (S, two), and confidentiality, integrity, and availability impact (C, I, and A, three each), as listed in Table~\ref{tab:metrics}. 


The score is not separable by metric once scope is involved, because a changed scope modifies both the impact formula and the weight of PR. For example, PR$=$L contributes a weight of $0.62$ to the exploitability term when the scope is unchanged and $0.68$ when the scope is changed. Severity categories are therefore not determined metric by metric, which motivates reasoning over complete vectors instead of metric marginals.

\begin{table}[!t]
\caption{CVSS v3.1 Base Metrics, Their Values, and the Size of Each Value Domain.}
\label{tab:metrics}
\centering
\small
\renewcommand{\arraystretch}{1.25}
\setlength{\tabcolsep}{10pt}
\begin{tabular}{@{}llc@{}}
\toprule
\multicolumn{1}{c}{\textbf{Metric}} &
\multicolumn{1}{c}{\textbf{Values}} &
\multicolumn{1}{c}{\textbf{Count}} \\
\midrule
Attack vector (AV) & Network, Adjacent, Local, Physical & 4 \\
Attack complexity (AC) & Low, High & 2 \\
Privileges required (PR) & None, Low, High & 3 \\
User interaction (UI) & None, Required & 2 \\
Scope (S) & Unchanged, Changed & 2 \\
Confidentiality (C) & High, Low, None & 3 \\
Integrity (I) & High, Low, None & 3 \\
Availability (A) & High, Low, None & 3 \\
\midrule
\textbf{Complete vectors} &
$4\cdot2\cdot3\cdot2\cdot2\cdot3\cdot3\cdot3$ &
\textbf{2,592} \\
\bottomrule
\end{tabular}
\end{table}


\subsection{Severity Resolution Framework}

\begin{figure}
    \centering
    \includegraphics[width=\linewidth]{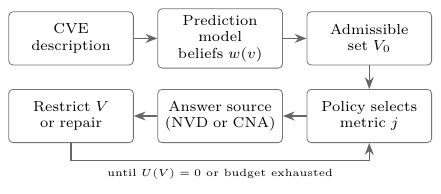}
    \caption{The severity-resolution pipeline. Beliefs $w(v)$ over the 2,592 CVSS v3.1 vectors define the admissible set $V_0$, and the policy asks one metric question per step until every vector in $V$ maps to one severity category or the budget is exhausted.}
    \label{fig:pipeline}
\end{figure}

Figure \ref{fig:pipeline} shows the severity-resolution pipeline. A prediction model maps the description to beliefs over complete vectors, a set-construction step converts the beliefs into an admissible set, and a policy asks metric questions until the category is resolved or the budget is exhausted.

\subsubsection{Resolution and Outcomes}

The state consists of a nonempty candidate set $V$ within the 2,592-vector universe $\mathcal V$, the queried metrics $Q$, and the remaining budget. The answer history is recorded for audit. Category ambiguity $U(V)$ counts represented severity categories minus one; resolution occurs when $U(V)=0$. The score interval $I(V)$ spans the minimum and maximum scores in $V$, computed using the CVSS v3.1 specification \cite{cvss31}. Admissibility means retention by the set rules, not verification against source documents.

A question returns a metric value or \textsc{Unavailable}. Hard filtering retains vectors with that value; $V[j{=}a]$ denotes the subset with metric $j$ equal to $a$. An unavailable answer leaves $V$ unchanged. Every attempt consumes one query, and queried metrics are not asked again. Acquisition ends at resolution, budget exhaustion, or a policy stop decision.

Correct and false resolution are the fractions of \emph{all} evaluated CVEs resolved to a category that agrees or disagrees with the selected NVD assessment. Their sum is the resolved fraction; the remainder is unresolved. Error among resolved CVEs divides false resolution by total resolution and is defined only when some CVEs resolve.

Resolution agrees with the reference whenever the reference vector remains in $V$. If it starts in $V_0$ and each answer retains its metric value, filtering preserves it at every step and never triggers a reset. Thus false resolution requires initial reference exclusion or an answer that excludes a reference value. These events can overlap and do not necessarily cause false resolution.

\subsubsection{Predictive Beliefs}

Per-metric predictors assign probabilities $p_j$ to each metric value given description $x$. Their product defines independent beliefs over complete vectors. Motivated by multiplicative probability models \cite{hinton2002training} and prior adjustment \cite{saerens2002adjusting}, we define the prior-corrected weights
\begin{equation}
w(v\mid x)\propto\prod_j p_j(v_j\mid x)
\left(\frac{\pi(v)}{\prod_j\pi_j(v_j)}\right)^\beta,
\label{eq:prior}
\end{equation}
where $\pi$ is the smoothed joint training prior, $\pi_j$ are the training marginals, and $\beta$ minimizes validation negative log-likelihood. All prior probabilities are positive. The ratio adjusts for training-label dependence; $\beta=0$ gives the independent product. This is a validation-tuned modeling choice, not an exact prior-shift correction: class balancing prevents automatically interpreting the lexical outputs as posteriors under the empirical training marginals.

The joint model assigns a class to every legal vector, including combinations absent from training. It follows the label-combination principle of label-powerset classification \cite{tsoumakas2010random} and uses shared metric representations \cite{caruana1997multitask}. We define its vector logits as
\begin{equation}
\ell(v\mid x)=\sum_{j=1}^{8}f_j(h(x))_{v_j}+r_\theta(h(x))_v,
\label{eq:joint}
\end{equation}
where $h(x)$ is the encoder representation, $f_j$ are metric heads, and $r_\theta$ is a 2,592-way residual head. Additive conditional potentials provide a related log-linear formulation \cite{lafferty2001conditional}; the residual architecture is defined here. A vector softmax gives the joint probabilities. Zero initialization of the residual makes the initial distribution factorize over metric-head softmax probabilities. Training minimizes joint-vector cross-entropy plus the mean of the eight metric cross-entropies, with equal weights.

\subsubsection{Candidate Sets}

Temperature scaling calibrates each metric distribution \cite{guo2017calibration}; joint models use their joint-distribution marginals. Each metric retains values whose calibrated probability reaches $\tau_j$, together with all values tied for maximum probability. The threshold is the empirical $\epsilon$-quantile of validation reference-value probabilities. This probability-threshold approach is motivated by set-valued classification \cite{sadinle2019least}. Its guarantees do not automatically extend to our combined construction.

The Cartesian product of retained metric values forms $\widetilde V_0$. Cross-metric pruning retains a vector when its original joint weight divided by the largest weight in $\widetilde V_0$ is at least $t$. The threshold $t$ is the $\epsilon_p$-quantile of that ratio for validation reference vectors surviving the per-metric step. Calibration changes the metric thresholds, while pruning uses the original joint weights. Positive weights and a nonempty validation conditioning subset give $0<t\leq1$, so at least one maximum-weight vector survives.

The targets $\epsilon$ and $\epsilon_p$ are not test-time error bounds. Finite-sample exclusion depends on the quantile convention and ties, metric exclusions accumulate at vector level, and pruning can further reduce inclusion. No coverage guarantee is claimed under temporal shift. The executed quantile convention remains to be verified.

\subsubsection{Question Selection}

Eligible metrics are unqueried metrics with multiple values represented in $V$; their set is $\mathcal J(V,Q)$, and $A_j(V)$ denotes the represented values of metric $j$. Normalizing model weights within $V$ defines the current belief distribution. Summing its mass by metric value gives answer probabilities, and summing by severity category gives category probabilities. Entropy uses $0\log0=0$. Policies share initial sets and answer-source configurations, but a common maximum budget permits different actual query use.

\emph{Fixed ordering (B1)} asks eligible metrics in the order AV, PR, UI, S, C, I, A, AC, fixed before testing. \emph{Greedy category entropy (B5)} chooses the metric minimizing expected category entropy after hard filtering, following expected-information selection \cite{lindley1956measure}. Greedy category information gain need not minimize total acquisition cost \cite{golovin2010near}.

\emph{Worst-case planning (P1)} recursively evaluates each represented answer and selects a question minimizing worst-case terminal ambiguity, using finite-horizon dynamic programming. Search stops at resolution, zero remaining depth, or no eligible metric. It replans after each answer with depth equal to the smaller of three and the remaining budget. Worst-case score width and question count are secondary lexicographic criteria; P1 stops when no question strictly improves ambiguity and width. It does not model unavailable answers. Exactness concerns the primary objective within the search horizon. Secondary-criterion aggregation and memoization require implementation verification; cache keys must distinguish remaining depth and any queried-metric state affecting eligibility.

\emph{Two-step expected-value planning (P2)} uses limited-horizon expectimax, related to value-of-information analysis \cite{howard1966information} and belief-state planning \cite{kaelbling1998planning}. It minimizes expected terminal ambiguity plus query costs, with an explicit stop action (Algorithm~\ref{alg:practical}). All reported runs use $\lambda=0.01$. Answerability $\alpha_j$ is 1 for reference answers, 0.7 for synthetic 30\% unavailability, and 0.820 for CNA answers, estimated from validation availability. Policies break metric ties in the order AV, AC, PR, UI, S, C, I, A; P2 retains \textsc{Stop} on an objective tie.

\begin{algorithm}[t]
\caption{Two-step expected-value question selection (P2)}
\label{alg:practical}
\begin{algorithmic}[1]
\REQUIRE state $V$, beliefs $w$, answerability $\alpha_j$, budget $b$, asked metrics $Q$, cost $\lambda$
\ENSURE metric to ask, or \textsc{Stop}
\STATE $d \leftarrow \min(2,b)$, \ $\mathit{best}\leftarrow U(V)$, \ $j^\ast\leftarrow$ \textsc{Stop}
\FORALL{metrics $j\notin Q$ with $|A_j(V)|>1$}
  \STATE $q_j \leftarrow \textsc{Value}(V,j,d,Q)$
  \IF{$q_j < \mathit{best}$}
    \STATE $\mathit{best}\leftarrow q_j$, \ $j^\ast\leftarrow j$
  \ENDIF
\ENDFOR
\RETURN $j^\ast$
\end{algorithmic}
\vspace{2pt}
\textbf{function} \textsc{Value}$(V,j,d,Q)$
\begin{algorithmic}[1]
\STATE $p_a \leftarrow \sum_{v\in V:\,v_j=a} w(v) \,/\, \sum_{v\in V} w(v)$ for each $a\in A_j(V)$
\STATE $E \leftarrow \sum_{a} p_a \cdot \textsc{Best}\bigl(V[j{=}a],\,d-1,\,Q\cup\{j\}\bigr)$
\STATE $E_\varnothing \leftarrow \textsc{Best}\bigl(V,\,d-1,\,Q\cup\{j\}\bigr)$
\RETURN $\alpha_j E + (1-\alpha_j)E_\varnothing + \lambda$
\end{algorithmic}
\vspace{2pt}
\textbf{function} \textsc{Best}$(V,d,Q)$
\begin{algorithmic}[1]
\IF{$U(V)=0$ \OR $d=0$ \OR $\mathcal J(V,Q)=\varnothing$}
  \RETURN $U(V)$
\ENDIF
\RETURN $\min\bigl(U(V),\ \min_{j\in\mathcal J(V,Q)}\textsc{Value}(V,j,d,Q)\bigr)$
\end{algorithmic}
\end{algorithm}

P2 plans hard-answer branches within the represented support. It does not model compatibility-set updates, contradictory-answer resets, or availability dependence across CNA questions. Its transition model is therefore approximate in CNA experiments. In particular, one unavailable CNA answer establishes vector-level missingness, while the fixed answerability estimate does not update after this observation.

\subsubsection{Answer Sources and Resets}

Reference answers return recorded NVD values. Synthetic unavailability independently withholds a queried answer with probability 0.30; no synthetic wrong-answer experiment is reported. CNA answers use the CNA-assigned v3.1 vector for the same CVE. A missing vector makes all metric answers unavailable. NVD is an assessment reference, not independently adjudicated truth, and CNA disagreement is not a measured analyst error rate.

Hard CNA filtering retains only the returned value. Noise-aware filtering instead retains every NVD value whose empirical conditional probability given the returned CNA value is at least $\rho$, and always retains the returned value itself. These compatibility sets, denoted $R_{\rho,j}(a)$, are estimated per metric from paired validation assessments. Disagreement matrices have precedents in observer modeling \cite{dawid1979maximum} and label-noise correction; this reverse-conditional threshold rule is defined here. It neither estimates latent truth nor applies loss correction. Unsupported CNA conditioning values require a documented fallback. The threshold $\rho$ is not a resolution-error bound.

If filtering empties $V$, the latest-answer reset applies only the newest answer to $V_0$; if that is empty, it applies that answer to $\mathcal V$. Earlier constraints are discarded, while their metrics remain queried. Resets can enlarge the set, make outcomes order-dependent, and prevent re-querying discarded constraints. No correctness or optimality guarantee is claimed for this repair rule.

Softmax probabilities and the smoothed lexical prior give positive weights in exact arithmetic. The stated numerical safeguard adds $10^{-12}$ before normalization. Any further fallback must define coherent joint, branch, and category probabilities; its executed behavior remains to be verified.

\section{Experimental Procedure}
\label{sec:experiment}

\subsection{Dataset and Data Processing}

The benchmark dataset is formed from the NVD containing 376,310 CVE records, after excluding 17,935 rejected records, 149 administrative stub descriptions, and 122,196 records without CVSS v3.1 vectors. The remaining dataset contains 236,030 CVEs and 83,055 records containing only CNA-provided assessments were reserved for answer-source analysis, while 152,975 NVD-scored CVEs were retained for model evaluation. Our chronological split contains 101,332 training records (before 2024), 23,259 validation records (2024) and 28,384 testing records ( from January 1, 2025 to August 11, 2026). A test description was marked as an exact duplicate if its normalized text matched a training description, and as a near duplicate if its character 3--5-gram TF-IDF cosine similarity to any training description was at least 0.9. The 49 near duplicates include all 12 exact duplicates and consist mainly of one-line vendor templates. All flagged CVEs were retained in every evaluation.


\subsection{Training Configurations}
\label{sec:train_config}

All models were fitted on training data, with all selection based on the 2024 validation split. TF-IDF uses word 1--2-grams and character 3--5-grams, capped at 200k features each, with eight class-balanced logistic regressions fitted by L-BFGS (maximum 2,000 iterations). Validation macro-F1 selects $C\in\{1,4,16\}$ per metric, and NLL selects $\beta\in\{0,0.25,\ldots,1\}$ in Eq.~\eqref{eq:prior}. Scratch networks use 256 words (fastText adds up to 256 bigrams), dropout 0.3/0.5/0.3 for fastText/TextCNN/BiLSTM, and eight epochs with batch size 64, AdamW weight decay $10^{-4}$, and a one-cycle learning rate peaking at $10^{-3}$. Pretrained encoders use 256 tokens, dropout 0.1, three epochs, batch size 32, AdamW weight decay 0.01, and 6\% warm-up followed by linear decay. Their learning rate is $5\times10^{-5}$, except DeBERTa-v3-large uses $10^{-5}$. All neural models use Eq.~\eqref{eq:joint}, a zero-initialized residual head, joint cross-entropy plus mean metric cross-entropy, gradient clipping at 1.0, and the checkpoint minimizing validation NLL. Seeds initialize PyTorch and NumPy generators. Neural training used a shared NVIDIA V100 32\,GB GPU with automatic mixed precision; DistilBERT and DeBERTa-v3-large required approximately 53 minutes and 6.5 hours per run, respectively.

\subsection{Evaluation Protocol}

The controlled setting hides $k$ reference metrics, chosen uniformly at random with a per-CVE seed, and answers queried metrics with their recorded values. Its starting set is the Cartesian product of the revealed reference values and the full value domains of the hidden metrics. The same mask is used for every policy. Its beliefs are the prior-corrected TF-IDF beliefs of Eq.~\eqref{eq:prior} or, in the prior-only row, the smoothed joint training prior $\pi$. The end-to-end setting builds the starting set from the model with nothing revealed. Budgets of 1, 2, 3, 4, and 6 questions were evaluated. The per-metric threshold used $\epsilon=0.01$ unless stated otherwise. Differences between policies are reported as paired bootstrap intervals over test CVEs with 1,000 resamples  and seed variation is reported separately as the standard deviation over three seeds.
The seed-0 end-to-end intervals in Table$~\ref{tab:policies}$ quantify paired variation across CVEs conditional on that fitted model. They do not account for between-seed training variation and do not establish robustness across training seeds. A common maximum budget also permits policy-specific early stopping.


\section{Results}
\label{sec:result}

Table \ref{tab:policies} compares the correctly resolved fraction achieved by Greedy Entropy (B5) and the Two-Step Planner (P2) across question budgets and evaluation settings. It also reports the Paired Difference P2$-$B5  with 95\% bootstrap confidence intervals  and the Mean Difference P1$-$B5 for the exact planner with a horizon of 3.  In controlled experiments using TF-IDF beliefs, P2 improves correct resolution from 0.416 to 0.433 with two questions and from 0.524 to 0.541 with  three questions. The largest improvement  occurs with prior beliefs  where P2 achieves 0.427 compared to 0.389 for B5. In the end-to-end setting P2 improves resolution for TextCNN from 0.757 to 0.770 at four questions and DistilBERT from 0.501 to 0.516 at two questions. However, at four questions, P2 performs below B5 for DistilBERT (from 0.847 to 0.823) and  DeBERTa-v3-large ( from 0.892 to 0.861), respectively.

\begin{figure}[!t]
\centering
\includegraphics[width=0.80\textwidth]{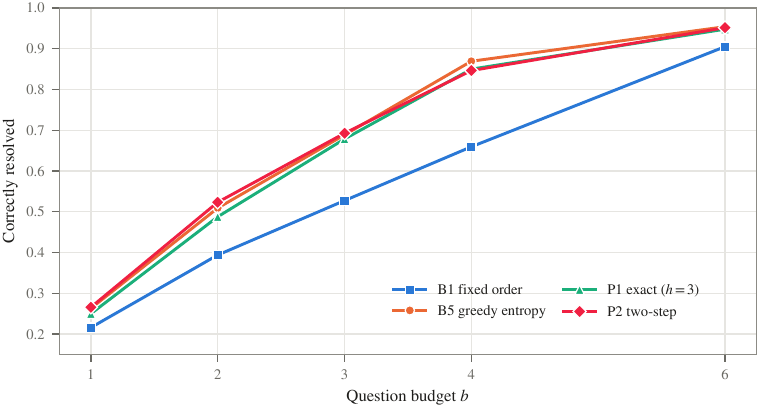}
\caption{Correctly resolved fraction of the 28,384 test CVEs against the question budget for the DistilBERT joint model with cross-metric pruning and reference answers.}
\label{fig:budget}
\end{figure}

When 30\% of metric answers are unavailable for DistilBERT, P2 achieves 0.433 and B5 achieves 0.430, while under CNA answers P2 and B5 yield 0.355 and 0.357 respectively. 
Overall, lookahead improves correct resolution in selected settings but does not consistently outperform greedy selection across models, question budgets and answer sources.
Fig.~\ref{fig:budget} shows the correctly resolved fraction against the budget for the DistilBERT joint model. Greedy entropy reduction (B5) resolves 0.509 of test CVEs with two questions and 0.869 with four, whereas the fixed expert ordering (B1) remains below it at every budget.

\begin{table*}[h]
\caption{Correctly Resolved Fraction for Greedy Entropy (B5) and the Two-Step Planner (P2), with the Paired Difference P2$-$B5 (95\% Bootstrap Interval over Test CVEs) and the Mean Difference P1$-$B5 for the Exact Planner with Horizon 3. End-to-End Rows Use Seed 0.}
\label{tab:policies}
\centering
\footnotesize
\begin{tabular}{@{}lccccc@{}}
\toprule
\multicolumn{1}{c}{\bf Setting} & $b$ & {\bf B5} & {\bf P2} & P2$-$B5 [95\% CI] & P1$-$B5 \\
\midrule
Controlled, $k=4$ hidden, TF-IDF beliefs & 2 & 0.416 & 0.433 & $+0.018$ [$+0.016$, $+0.019$] & $-0.085$ \\
Controlled, $k=5$ hidden, TF-IDF beliefs & 3 & 0.524 & 0.541 & $+0.017$ [$+0.015$, $+0.020$] & $-0.148$ \\
Controlled, $k=4$, prior beliefs only & 2 & 0.389 & 0.427 & $+0.038$ [$+0.036$, $+0.040$] & $-0.059$ \\
End-to-end, TextCNN & 4 & 0.757 & 0.770 & $+0.014$ [$+0.011$, $+0.016$] & $-0.013$ \\
End-to-end, DistilBERT & 2 & 0.501 & 0.516 & $+0.015$ [$+0.013$, $+0.016$] & $-0.014$ \\
End-to-end, DistilBERT & 4 & 0.847 & 0.823 & $-0.023$ [$-0.026$, $-0.020$] & $-0.013$ \\
End-to-end, DeBERTa-v3-large & 4 & 0.892 & 0.861 & $-0.031$ [$-0.034$, $-0.029$] & $-0.034$ \\
End-to-end, 30\% unavailable, DistilBERT (per-metric sets) & 4 & 0.430 & 0.433 & $+0.003$ [$-0.002$, $+0.009$] & $-0.014$ \\
End-to-end, CNA answers, DistilBERT & 4 & 0.357 & 0.355 & $-0.002$ [$-0.004$, $+0.000$] & $-0.008$ \\
\bottomrule
\end{tabular}
\end{table*}

Table \ref{tab:ladder} compares prediction quality and severity resolution across eight models under B5 Policy, Reference Answers, Cross-Metric Pruning. DeBERTa-v3-large achieves the highest macro-F1 of 0.809 and top-1 accuracy of 0.557, followed by SecureBERT with a macro-F1 of 0.801 and top-1 accuracy of 0.530. However, higher F1 score does not translate into better severity resolution. DistilBERT achieves the highest correct resolution of 0.509 with two questions, while SecureBERT achieves the highest correct resolution of 0.881 with a budget of four questions. Reference vector inclusion remains between 0.911 and 0.928 with the average candidate set size ranging from 19 to 72 vectors.

\begin{table*}[h]
\caption{Prediction Quality and Resolution for Each Model on the Test Split (B5 Policy, Reference Answers, Cross-Metric Pruning). F1 Is the Mean Per-Metric Macro-F1, Top-1 the Fraction of CVEs Whose Most Probable Vector Is the Reference Vector, Incl.\ the Fraction of Starting Sets Containing the Reference Vector, and $|V_0|$ the Mean Starting-Set Size.}
\label{tab:ladder}
\centering
\footnotesize
\begin{tabular}{@{}lccccccc@{}}
\toprule
\multicolumn{1}{c}{\bf Model} & \multicolumn{1}{c}{\bf F1} & \multicolumn{1}{c}{\bf Top-1} & \multicolumn{1}{c}{\bf Incl.} & $|V_0|$ & Correct, $b{=}2$ & Correct, $b{=}4$ & False, $b{=}4$ \\
\midrule
TF-IDF + LR & 0.765 & 0.439 & 0.916 & 53 & 0.342 & 0.754 & 0.028 \\
fastText & $0.695\pm0.017$ & $0.391\pm0.019$ & 0.928 & 72 & $0.261\pm0.013$ & $0.713\pm0.020$ & 0.024 \\
TextCNN & $0.707\pm0.018$ & $0.375\pm0.017$ & 0.911 & 53 & $0.318\pm0.022$ & $0.724\pm0.024$ & 0.028 \\
BiLSTM & $0.761\pm0.008$ & $0.454\pm0.013$ & 0.920 & 48 & $0.394\pm0.019$ & $0.784\pm0.014$ & 0.031 \\
DistilBERT & $0.791\pm0.004$ & $0.516\pm0.007$ & 0.917 & 24 & $0.509\pm0.011$ & $0.869\pm0.017$ & 0.033 \\
SecureBERT & $0.801\pm0.004$ & $0.530\pm0.001$ & 0.912 & 19 & $0.498\pm0.022$ & $0.881\pm0.009$ & 0.034 \\
ModernBERT & $0.796\pm0.004$ & $0.519\pm0.012$ & 0.918 & 25 & $0.484\pm0.028$ & $0.866\pm0.016$ & 0.032 \\
DeBERTa-v3-large & $0.809\pm0.004$ & $0.557\pm0.012$ & 0.917 & 19 & $0.501\pm0.003$ & $0.880\pm0.017$ & 0.033 \\

\bottomrule

\end{tabular}
\end{table*}

\begin{figure}[htbp]
\centering
\includegraphics[width=0.80\textwidth]{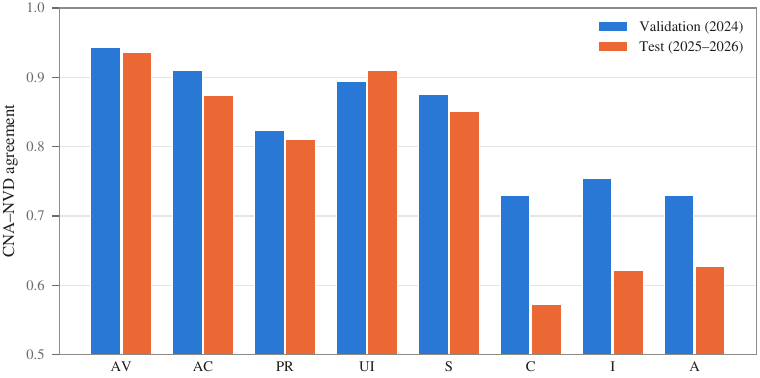}
\caption{Per-metric agreement between CNA and NVD CVSS v3.1
vectors for CVEs with both assessments. The impact metrics
C, I, and A exhibit the lowest agreement, with a substantial
decline from the validation period to the test period.}
\label{fig:agreement}
\end{figure}
Figure \ref{fig:agreement} shows the per-metric agreement between the CNA and NVD vectors. The CNA vector is available for 0.633 of test CVEs and 0.820 of validation CVEs. The agreement is at least 0.85 for AV, AC, UI, and S, whereas it falls below 0.63 for the three impact metrics on the test split. Among records with both vectors, severity-category agreement is 0.442 in the test period and 0.633 in validation. The two periods contain different CVEs and source mixtures, so this comparison alone does not isolate temporal deterioration.

Table \ref{tab:cna} compares correct and false severity resolution at a four question budget using B5 under NVD reference, hard CNA and noise-aware CNA answers ($\rho=0.1$).  Under reference answers, TextCNN, DistilBERT and DeBERTa-v3-large model achieves correct resolution of 0.724, 0.869 and 0.880, with false resolution rates of 0.028, 0.033 and 0.033 respectively.  Hard CNA answers reduce the correct resolution to 0.287 for TextCNN, 0.363 for DistilBERT and 0.364 for DeBERTa-v3-large model respectively.  Applying the CNA answers with $\rho=0.1$ reduces the false resolution to 0.020, 0.029 and 0.031 for TextCNN, DistilBERT and DeBERTa-v3-large model respectively. Correct resolution also decreases to 0.139, 0.195 and 0.198 respectively, indicating a trade-off between correct and false resolution.


\begin{table}[htbp]
\caption{Correct and False Resolution at $b=4$ (B5) under Reference, Hard CNA, and Noise-Aware CNA ($\rho=0.1$) Answers.}
\label{tab:cna}
\centering
\small
\setlength{\tabcolsep}{9pt}
\renewcommand{\arraystretch}{1.25}
\begin{tabular}{@{}lcccccc@{}}
\toprule
& \multicolumn{2}{c}{\textbf{Reference}}
& \multicolumn{2}{c}{\textbf{CNA, hard}}
& \multicolumn{2}{c}{\textbf{CNA, $\rho{=}0.1$}} \\
\cmidrule(lr){2-3}
\cmidrule(lr){4-5}
\cmidrule(lr){6-7}
\multicolumn{1}{c}{\textbf{Model}}
& \textbf{Corr.} & \textbf{False}
& \textbf{Corr.} & \textbf{False}
& \textbf{Corr.} & \textbf{False} \\
\midrule
TextCNN & 0.724 & 0.028 & 0.287 & 0.135 & 0.139 & 0.020 \\
DistilBERT & 0.869 & 0.033 & 0.363 & 0.153 & 0.195 & 0.029 \\
DeBERTa-v3-large & 0.880 & 0.033 & 0.364 & 0.156 & 0.198 & 0.031 \\
\bottomrule
\end{tabular}
\end{table}


\section{Discussion and Limitations}
\label{sec:discussion}
Prediction quality affects severity resolution through the construction of the starting set. Higher metric macro-F1 does not consistently produce better two-question resolution under the evaluated thresholds, because reference inclusion and category composition also influence the outcome. The similar results across pretrained encoders therefore do not establish a general performance plateau. Comparisons at matched inclusion or false-resolution fractions are needed to separate model quality from threshold selection. Candidate sets have no coverage guarantee, and validation-selected calibration and pruning can exclude reference vectors under temporal shift. 


Recorded CNA answers produce more false resolution than reference answers for the evaluated trained models, but this comparison changes both answer agreement and availability. Correctness denotes agreement with the selected NVD assessment, which is not independently adjudicated ground truth. Each CNA vector supplies all eight metric answers, so missingness and disagreement are dependent across questions. The latest-answer reset can also discard earlier constraints while leaving their metrics marked as queried, and the planning model does not explicitly represent these resets or noise-aware transitions. Matched-availability comparisons and repair ablations are needed to distinguish these effects. 
The experiments simulate acquisition from recorded assessments; they do not evaluate document-level evidence verification, human answer accuracy, or the time required to obtain an answer.
During vulnerability assessment in an industrial IoT system, an analyst may determine the privileges required by reviewing vendor advisories or verify the availability impact through controlled device testing. Although these verification tasks differ in time, effort, and resource requirements, our experimental evaluation assumes a uniform cost for each query.

\section{Conclusion}
\label{sec:conclusion}
We studied CVSS v3.1 category resolution through sequential acquisition of metric values on 152,975 NVD-scored CVEs. Under reference answers and a two-question budget, correct resolution increased from 0.261 for fastText to 0.509 for DistilBERT, alongside smaller starting sets. Four pretrained encoders had similar outcomes under the tested construction. The largest reported planning gain over greedy category-entropy reduction was 0.038, and several larger-budget comparisons favored the greedy policy. Hard CNA answers yielded false-resolution fractions of 0.135--0.156 for the evaluated trained models at four questions. These outcomes support evaluating starting-set inclusion, correct resolution, false resolution, and answer availability together. They do not establish unconditional reliability or identify a single cause of the observed differences.

Our future work will compare answer sources at matched availability, investigate contradiction-handling rules and threshold sensitivity, and evaluate reasoning-capable LLMs against existing question selection policies. Human studies with independently adjudicated evidence are needed to determine whether metric questions reduce assessment effort and whether acquired answers support correct category decisions.


\section*{Acknowledgment} 
This research is supported partially by the U.S. National Science Foundation (Award\#: 2319802).

\bibliography{refs}{}
\bibliographystyle{plain}

\end{document}